\documentclass[sigconf]{acmart}

\usepackage{graphicx}
\usepackage{amsmath}
\usepackage{booktabs}
\usepackage{multirow}
\usepackage{subcaption}

\renewcommand\footnotetextcopyrightpermission[1]{}
\newcommand{\yolo}{YOLO26}
\newcommand{\nnunet}{nnU-Net}
\newcommand{\medsam}{MedSAM2}
\newcommand{\dice}{Dice score}
\newcommand{\bratious}{BraTioUS}

\begin{document}

\title{Brain Tumor Detection using intraoperative Ultrasound (ioUS)}

\author{Greg Bisbjerg}
\email{pbisbje1@jhu.edu}
\affiliation{%
  \institution{Johns Hopkins University}
  \city{Baltimore}
  \state{Maryland}
  \country{USA}
}

\author{Lauren Dominello}
\email{ldomine1@jhu.edu}
\affiliation{%
  \institution{Johns Hopkins University}
  \city{Baltimore}
  \state{Maryland}
  \country{USA}
}

\author{Patrick Li}
\email{pli50@jhu.edu}
\affiliation{%
  \institution{Johns Hopkins University}
  \city{Baltimore}
  \state{Maryland}
  \country{USA}
}

\author{Douglas McDonough}
\email{dmcdono7@jh.edu}
\affiliation{%
  \institution{Johns Hopkins University}
  \city{Baltimore}
  \state{Maryland}
  \country{USA}
}

\author{Steven Qian}
\email{sqian17@jhu.edu}
\affiliation{%
  \institution{Johns Hopkins University}
  \city{Baltimore}
  \state{Maryland}
  \country{USA}
}

\author{Alhassan S. Yasin}
\email{ayasin1@jhu.edu}
\orcid{0009-0001-8033-9850}
\affiliation{%
  \institution{Johns Hopkins University}
  \city{Baltimore}
  \state{Maryland}
  \country{USA}
}

\begin{abstract}
Intraoperative ultrasound (ioUS) is an inexpensive, real-time alternative to intraoperative MRI for guiding glioma resection, but its images are noisy, contain artifacts, and offer low contrast between healthy and tumorous tissue, which makes automated tumor delineation challenging. Prior work on the Brain Tumor Intraoperative Ultrasound (\bratious{}) dataset has shown that deep learning can segment gliomas in ioUS, reaching a median Dice similarity coefficient (DSC) of 0.90 with \nnunet{}~\cite{baseline}. In this study we evaluate three state-of-the-art architectures---\yolo{}, \nnunet{}, and \medsam{}---on \bratious{} under a patient-level split and investigate \emph{model chaining}, in which \yolo{} first localizes each tumor with a bounding box that is then used either to prompt \medsam{} or to crop the input to \nnunet{}. Chaining raised the mean DSC of \medsam{} from 0.572 to 0.908, and its median DSC of 0.939 is 0.039 above the published baseline. A five-fold \nnunet{} ensemble reached a median DSC of 0.959 on full images and 0.933 when chained with \yolo{}, and \nnunet{} trained on cropped images reached its best epoch at epoch 77 instead of 930. The assembled \yolo{}--\nnunet{} pipeline segments a full image in 1.054\,s on average, with \yolo{} and \nnunet{} inference taking only 0.051\,s and 0.067\,s respectively, indicating that model chaining is a viable route to real-time glioma segmentation from ioUS alone.
\end{abstract}


\maketitle
\fancyfoot{}
\fancyhead{}
\thispagestyle{empty}

\section{Introduction}
\label{sec:introduction}

Gliomas account for approximately 80\% of all malignant brain tumors, affecting roughly 6 in every 100,000 people each year in the United States~\cite{esteban2026}. Despite advances in neuro-oncology, the prognosis for glioma patients remains poor. Maximizing the extent of resection is crucial for survival~\cite{sanai2008extent}, yet it is especially challenging because of the tumors' infiltrative growth, their proximity to critical brain structures, and the intraoperative brain shift that occurs after the initial incision~\cite{esteban2026}. Safely achieving a maximal resection therefore depends on robust intraoperative imaging.

Intraoperative MRI (ioMRI) is currently the gold standard for acquiring high-resolution images to confirm resection margins, and has been shown to increase the extent of resection in glioma surgery~\cite{senft2011iomri}. While highly accurate, ioMRI is prohibitively expensive, imposes significant space requirements on the operating room, and remains inaccessible to many surgical centers because of its logistical demands~\cite{frisk2024}.

Intraoperative ultrasound (ioUS) is a more cost-effective and practical alternative that provides real-time imaging during surgery. However, ioUS images are noisy, contain artifacts, and present low contrast between healthy and cancerous tissue~\cite{Cepeda,dorent2024}, which makes them difficult to interpret even for expert neurosurgeons. There is consequently a need for automated, real-time glioma segmentation in ioUS. Although previous convolutional neural network (CNN) research has laid a foundation for ioUS segmentation~\cite{carton2020,dorent2024}, current solutions struggle to balance real-time inference speed with pixel-level accuracy.

This work explores three architectures for ioUS glioma segmentation, namely rapid object detection with \yolo{}~\cite{ultralytics} and dedicated segmentation with \nnunet{}~\cite{nnUNet} and \medsam{}~\cite{MedSAM2}, together with \emph{model chaining}, in which the detector's bounding boxes are fed forward into the segmentation models. The contributions of this study are threefold:
\begin{enumerate}
  \item a benchmark of \yolo{}, \nnunet{}, and \medsam{} on the multicenter \bratious{} dataset~\cite{esteban2026}, using patient-level splits and five-fold cross-validation;
  \item an evaluation of model chaining, showing that \yolo{} bounding boxes substantially improve \medsam{}, and that training \nnunet{} on tumor-centered crops lets it converge roughly an order of magnitude faster (best epoch 77 instead of 930); and
  \item an end-to-end latency analysis of the assembled \yolo{}--\nnunet{} pipeline that identifies preprocessing, rather than model inference, as the remaining bottleneck for real-time use.
\end{enumerate}

\subsection{Related Work}
\label{sec:related}

Earlier work on ioUS in neurosurgery examined tumor classification on contrast-enhanced ultrasound~\cite{ritschel2015} and segmentation-based registration of ultrasound volumes for glioma resection~\cite{canalini2019}. More recent research has focused on deep learning approaches for outlining tumors and surgical cavities. Carton et al.\ demonstrated that 3D U-Net models could effectively segment resection cavities, but noted high latency from processing full 3D volumes, which made the approach impractical for real-time surgical use~\cite{carton2020}. In follow-up work, Carton et al.\ developed a 3D U-Net that simultaneously segments tumors, cavities, and surrounding anatomy~\cite{carton2021}. This improved tumor boundary identification, but processing of the 3D views remained slow and the limited amount of annotated data constrained the models.

To address limited ioUS data while achieving real-time performance, Dorent et al.\ introduced a patient-specific 2D U-Net framework~\cite{dorent2024}. Their approach uses variational autoencoders to generate synthetic ioUS images from preoperative MRI scans. While this yields real-time 2D segmentations tailored to individual patient anatomy without an intraoperative tracking system, it requires annotated preoperative MRI data and a separate model to be trained for every patient.

For tumor detection, Cepeda et al.\ trained YOLO11 architectures on the \bratious{} dataset for glioma detection. Their models achieved high precision at fast inference speeds, demonstrating that YOLO11 is effective for real-time tumor localization~\cite{Cepeda}. In a companion multicenter study on the same dataset, \nnunet{} reached a median Dice similarity coefficient of 0.90 for glioma segmentation, which serves as the benchmark for the present work~\cite{baseline}.

Together, these studies highlight a gap in the literature: high-speed tumor segmentation using only intraoperative ultrasound data. The goal of this project is to close that gap by building on established models and frameworks and combining them to improve both accuracy and speed, thereby producing segmentations that can aid the surgeon during the procedure.

\section{Dataset}
\label{sec:dataset}

\subsection{BraTioUS}
\label{sec:bratious}

This project uses the \bratious{} (Brain Tumor Intraoperative Ultrasound) dataset~\cite{esteban2026}. It contains 1,669 images from 142 glioma patients, collected through a collaboration of six international hospitals: Rio Hortega University Hospital (Spain), Tata Memorial Center (India), Le Centre Hospitalier R\'egional Universitaire de Tours (France), Carlo Besta Neurological Institute (Italy), Massachusetts General Hospital (USA), and the University of Palermo (Italy)~\cite{baseline}. The dataset includes both high- and low-grade pre-resection gliomas, and the ground-truth segmentation labels were constructed with expert correction of the tumor boundaries~\cite{esteban2026}.

The dataset is distributed as three ZIP archives. The first contains metadata with anonymized information about each tumor. The second contains the intraoperative ultrasound images in Neuroimaging Informatics Technology Initiative (NIfTI, \texttt{.nii}) format. The third contains the corresponding tumor segmentation labels, also in NIfTI format.

\subsection{Preprocessing and Data Split}
\label{sec:preprocessing}

Four images in the original dataset had no associated label and were removed before splitting, leaving 141 patients in the final data. The data were then divided into training, validation, and test sets at the patient level, so that no patient contributed images to more than one set, preventing data leakage between sets. The held-out test set comprises 15\% of the patients (22 of 141) and 187 images. The same training, validation, and test sets were used as input for all models to ensure a consistent comparison. Five-fold cross-validation was performed on the training and validation data; for \nnunet{} and \medsam{} the predictions of the five trained folds were ensembled, and for \yolo{} the best fold was used (Section~\ref{sec:yolo_results}).

\subsection{Individual Tumor Extraction}
\label{sec:individual_tumors}

To mimic the bounding boxes that \yolo{} would later produce, the images were cropped around the ground-truth label of each individual tumor. An individual tumor was defined as a set of contiguously connected pixels marked in the ground truth. Table~\ref{tab:tumor_size_counts} summarizes the size distribution of the 1,803 connected components extracted in this way. The distribution is highly bimodal: the overwhelming majority (1,686 components, 93.5\%) exceed 1,000 pixels, but 83 components (4.6\%) consist of 10 pixels or fewer, and only 34 fall in between. Because such tiny fragments carry almost no anatomical information and can distort overlap-based metrics~\cite{ostmeier2022}, tumors of 10 pixels or fewer were removed from the training data.

\begin{table}[htbp]
  \centering
  \caption{Distribution of individual (connected-component) tumors in \bratious{} by pixel area.}
  \label{tab:tumor_size_counts}
  \begin{tabular}{lr}
    \toprule
    \textbf{Pixel Area} & \textbf{Count} \\
    \midrule
    0--5       & 69   \\
    5--10      & 14   \\
    10--25     & 16   \\
    25--50     & 6    \\
    50--100    & 1    \\
    100--250   & 3    \\
    250--500   & 4    \\
    500--1000  & 4    \\
    1000+      & 1686 \\
    \midrule
    \textbf{Total} & \textbf{1803} \\
    \bottomrule
  \end{tabular}
\end{table}

\subsection{Augmentation}
\label{sec:augmentation}

Data augmentation was applied to enlarge the effective training set, a standard remedy for the small training sets typical of medical imaging. All three models used the transforms from \nnunet{}'s built-in preprocessing pipeline to create ``new'' input images. The following transformations were applied to the training images: ``rotations, scaling, Gaussian noise, Gaussian blur, brightness, contrast, simulation of low resolution, gamma correction and mirroring''~\cite{nnUNet}. This encourages the models to learn more robust features during training.

\section{Methodology}
\label{sec:methodology}

\begin{figure*}[t]
  \centering
  \includegraphics[width=0.62\textwidth]{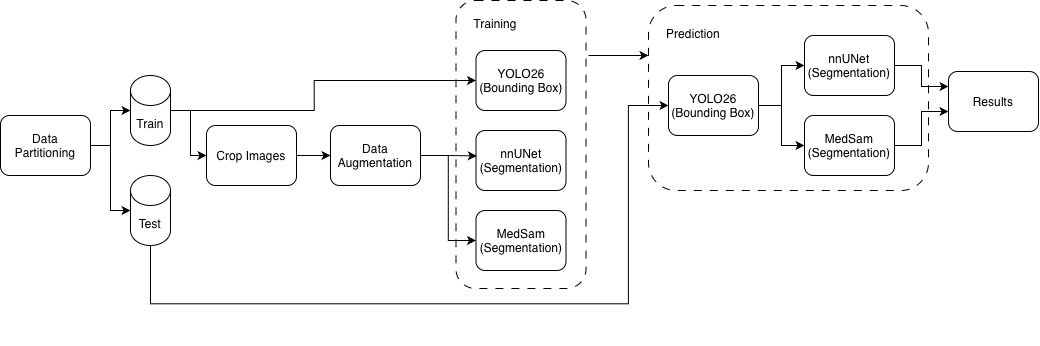}
  \caption{Model pipeline. After patient-level partitioning, the training images are used directly to train \yolo{} (bounding boxes) and are cropped around each tumor and augmented before training \nnunet{} and \medsam{} (segmentation). At prediction time, \yolo{} localizes each tumor in a test image and its bounding box is passed to \nnunet{} or \medsam{} for segmentation.}
  \label{fig:pipeline}
\end{figure*}

Figure~\ref{fig:pipeline} gives an overview of the complete workflow. The data are first partitioned at the patient level into training and test sets. During training, \yolo{} is trained for bounding-box generation directly on the training images, while for \nnunet{} and \medsam{} the training images are cropped around each tumor and augmented (Sections~\ref{sec:individual_tumors} and~\ref{sec:augmentation}) before being used to train the segmentation models; the uncropped baselines of Section~\ref{sec:results} skip the cropping step. During prediction, a held-out test image passes first through \yolo{}, whose bounding box is then handed to \nnunet{} or \medsam{}, and the resulting segmentations are collected for evaluation against the ground truth.

\subsection{Model Selection}
\label{sec:model_selection}

Three architectures were selected because they represent the current state of the art in medical image analysis and have complementary strengths for the \bratious{} dataset: \yolo{}, \nnunet{}, and \medsam{}.

\yolo{}, the latest generation of the You Only Look Once family of single-stage detectors~\cite{redmon2016yolo,ultralytics}, serves as the initial object detector, acting as a first pass that identifies the region of interest and generates a bounding box around each tumor. Because \yolo{} also provides an instance-segmentation head, detection and segmentation metrics can be computed at this stage to assess the strength of its glioma detection on its own.

\nnunet{}~\cite{nnUNet} is widely regarded as the gold standard in medical image segmentation. It is a self-configuring framework built on the U-Net architecture~\cite{ronneberger2015unet}, whose skip connections preserve spatial information, and it provides extensive utilities for training and processing image data, including a preprocessing pipeline that applies data augmentation on the fly. This code was adapted to standardize the inputs to \yolo{} and \medsam{} as well.

\medsam{}~\cite{MedSAM2} is an adaptation of Meta's Segment Anything Model~\cite{kirillov2023sam} that has been fine-tuned for medical imaging. It requires a point or bounding-box prompt as input: it is designed to be prompted with a target location and then segments the structure within that window.

\subsection{Model Chaining}
\label{sec:model_chaining}

To further improve segmentation performance, the models were chained as shown in the prediction branch of Figure~\ref{fig:pipeline}. Model chaining links models in sequence, with the output of one model used as the input to the next. First, \yolo{} processes the input image and produces a bounding box around each tumor. For \medsam{}, this bounding box is supplied as the prompt, and segmentation is performed within the estimated tumor boundary. For \nnunet{}, the image is instead cropped to the bounding box and segmentation is performed on the cropped image. In both cases the intent is to reduce the computational load and to narrow the segmentation window, which may in turn improve performance.

\subsection{Individual Performance Baselines}
\label{sec:baselines}

Each of the three models was also evaluated on its own to establish a baseline for comparison. All models underwent hyperparameter tuning on the validation set to optimize their individual performance.

\subsection{Evaluation Criteria}
\label{sec:validation_criteria}

Following the relevant literature, the models were assessed with several metrics. The Dice similarity coefficient (DSC)~\cite{dice1945} is the primary metric, measuring the overlap between a model's prediction and the ground truth. The target for glioma segmentation is to surpass a DSC of 0.85, a commonly used threshold for medical-grade segmentation~\cite{esteban2026}. As an external benchmark, Cepeda et al.\ previously achieved a median DSC of 0.90 on \bratious{} tumors using \nnunet{} alone~\cite{baseline}. Mean average precision (mAP), computed at an intersection-over-union (IoU) threshold of 0.50 (mAP@50) and averaged over thresholds from 0.50 to 0.95 (mAP@50--95), is used to evaluate tumor detection, together with precision and recall (sensitivity). Because Dice is known to be sensitive to small or empty reference annotations~\cite{ostmeier2022}, very small tumor components were handled as described in Section~\ref{sec:individual_tumors}. Latency and processing speed were measured as well.

\subsection{Image Reconstruction}
\label{sec:reconstruction}

All metrics, including the \dice{}, were computed on full images rather than per tumor. When an image contained multiple tumors, the individual predictions had to be combined into a single prediction mask. The reconstruction step groups all cropped predictions by their original image and places them on an empty mask of the original size: cropped predictions are mapped back into the original image coordinate system by crop-to-original ultrasound image registration and evaluated against the original full-image ground-truth masks. This also resolves cases in which a crop included part of a neighboring tumor that was already being predicted in its own crop.

\begin{figure}[htbp]
  \centering
  \includegraphics[width=0.35\linewidth]{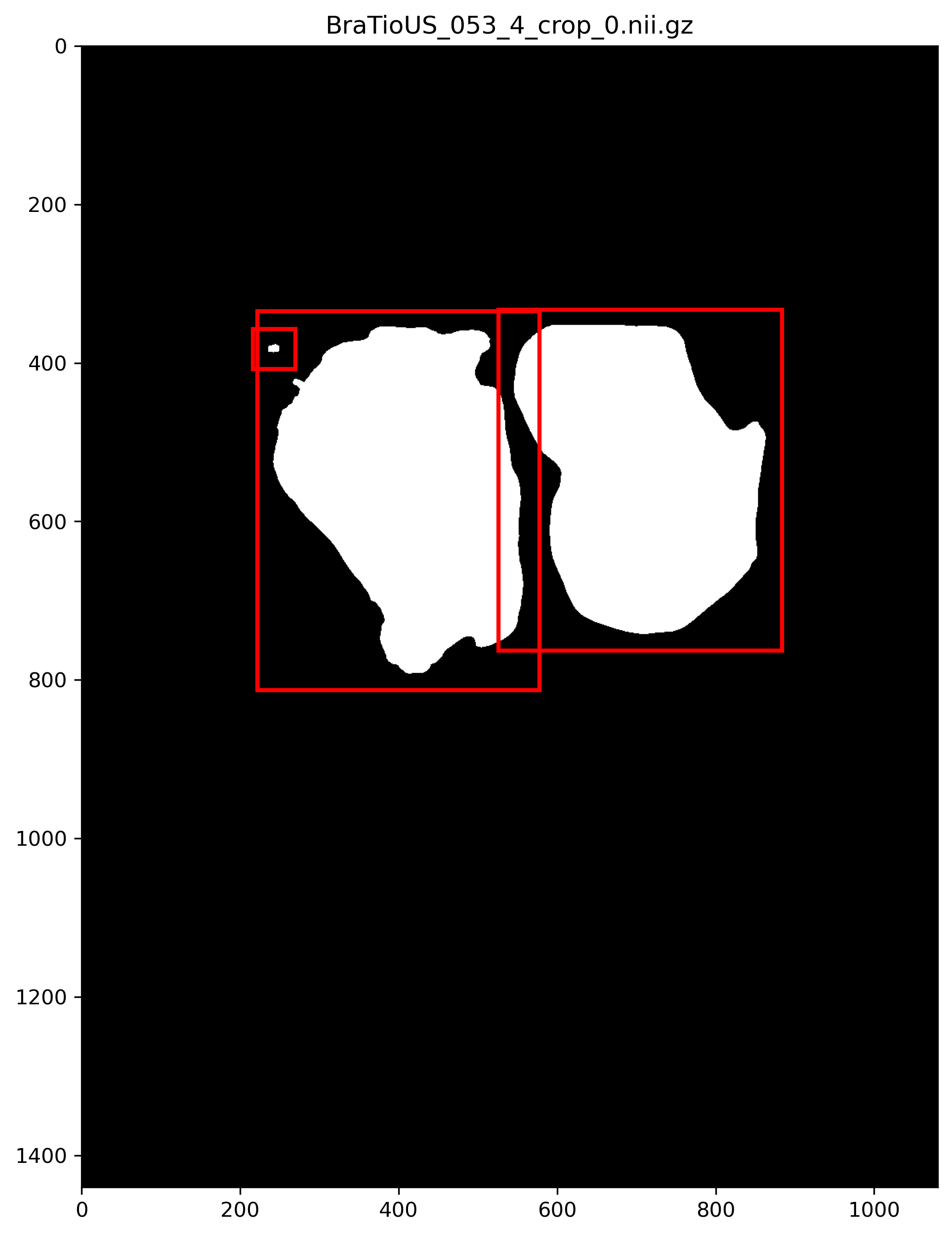}
  \caption{Individual tumor bounding boxes (red) around the three ground-truth tumor components (white) of a single \bratious{} image (case 053, slice 4).}
  \label{fig:tumor_bbox}
\end{figure}

Figure~\ref{fig:tumor_bbox} shows the ground-truth mask of an image with three tumor components: two large, adjacent tumors and a small fragment next to the left one. The bounding boxes of the two large tumors overlap, so the crop of the left tumor also contains the edge of the right tumor; without reconstruction into a shared coordinate space, this overlapping region would be predicted, and counted, twice. In the cropped pipeline, a bounding box was generated around each detected tumor, either manually from the ground truth or by \yolo{}; each tumor was then cropped to its bounding box, segmented individually, and the prediction placed back into the original coordinate space.

\section{Results}
\label{sec:results}

\subsection{YOLO26}
\label{sec:yolo_results}

\subsubsection{Training Methodology}
\yolo{} was fine-tuned on \bratious{} by transfer learning in five folds; the best fold and epoch were used both to measure its individual performance and to create the bounding boxes for the multi-model pipeline. The model was initialized with pretrained weights from Ultralytics~\cite{ultralytics}, an open-source general-purpose object detection and instance segmentation model whose features already capture edges, textures, and shapes, and was then fine-tuned on the \bratious{} brain tumor ultrasound images. Because \bratious{} stores 2D ultrasound images in NIfTI format, the images were converted to PNG with YOLO polygon annotations before training.

Hyperparameters were tuned with a grid search over four parameters: model scale (nano vs.\ small, given the relatively small size of \bratious{}), initial learning rate (0.001 vs.\ 0.01), batch size (8 vs.\ 16), and mosaic augmentation intensity (0 vs.\ 0.5), for 16 unique configurations. Each configuration was trained for 20 epochs, and the one achieving the highest mask mAP@50--95 was selected.

The winning configuration was then trained on each of the five folds, which used the same training, validation, and test splits as \nnunet{} and \medsam{}. Training was configured for up to 1,000 epochs with early stopping at a patience of 50 epochs, so that training halts automatically if the validation mask mAP@50--95 does not improve for 50 consecutive epochs. For the best fold, training halted at epoch 202 and the best weights were recorded at epoch 143.

\begin{figure*}[t]
  \centering
  \begin{subfigure}[b]{0.245\textwidth}
    \centering
    \includegraphics[width=\linewidth]{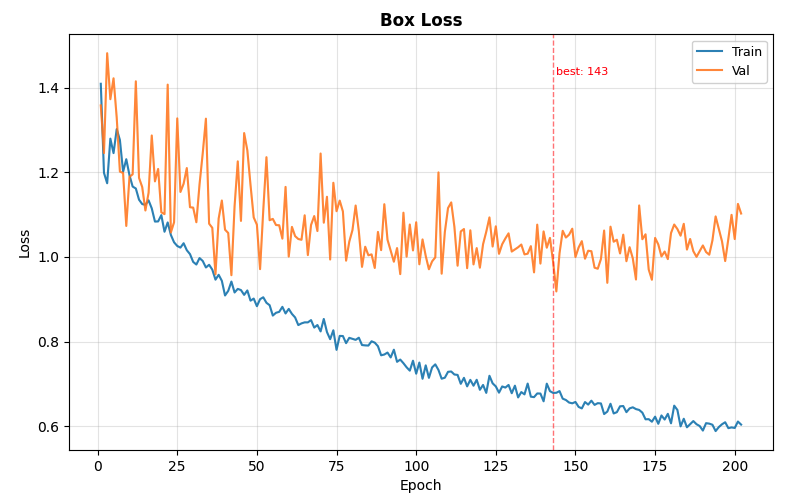}
    \caption{Bounding-box (CIoU) loss}
    \label{fig:yolo_box_loss}
  \end{subfigure}\hfill
  \begin{subfigure}[b]{0.245\textwidth}
    \centering
    \includegraphics[width=\linewidth]{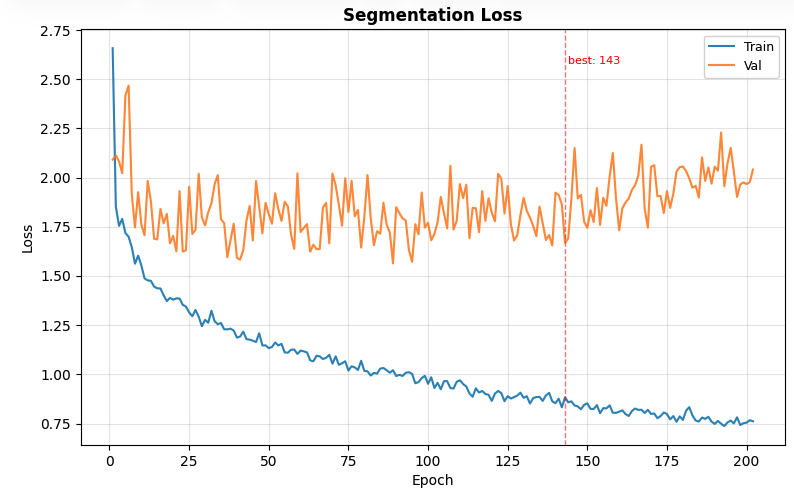}
    \caption{Segmentation (binary cross-entropy) loss}
    \label{fig:yolo_seg_loss}
  \end{subfigure}\hfill
  \begin{subfigure}[b]{0.245\textwidth}
    \centering
    \includegraphics[width=\linewidth]{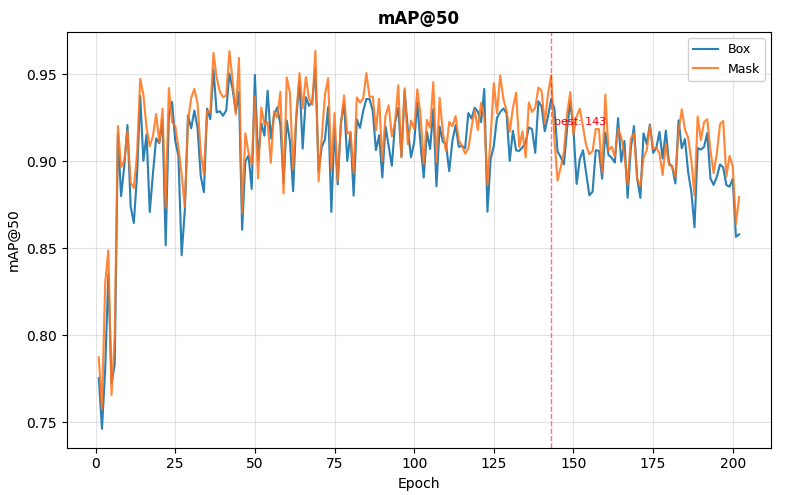}
    \caption{mAP@50 for boxes and masks}
    \label{fig:yolo_map50}
  \end{subfigure}\hfill
  \begin{subfigure}[b]{0.245\textwidth}
    \centering
    \includegraphics[width=\linewidth]{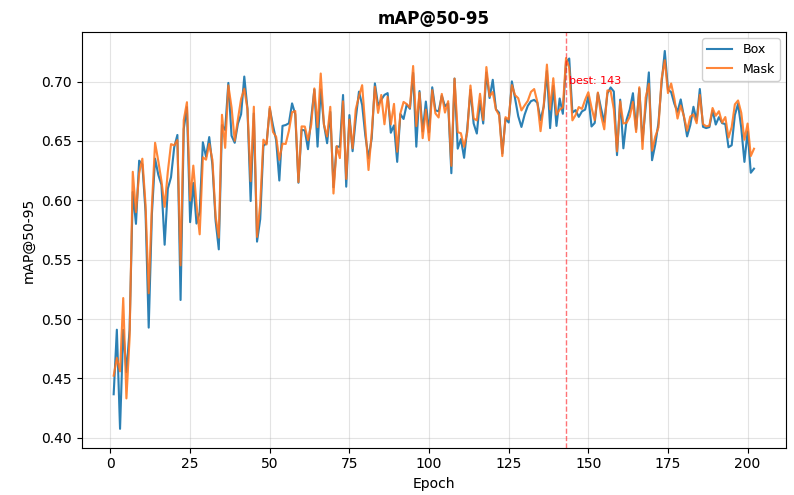}
    \caption{mAP@50--95 for boxes and masks}
    \label{fig:yolo_map5095}
  \end{subfigure}
  \caption{\yolo{} training and validation curves over epochs for the best fold. The dashed line marks the best epoch (143), selected by validation mask mAP@50--95.}
  \label{fig:yolo_training}
\end{figure*}

Separate losses were used for the two heads: complete IoU (CIoU) loss for bounding-box localization and binary cross-entropy loss for the pixel-level segmentation masks. Figure~\ref{fig:yolo_training} shows the training and validation curves of the best fold. In both loss panels (Figures~\ref{fig:yolo_box_loss} and~\ref{fig:yolo_seg_loss}) the training loss decreases steadily over all 202 epochs, whereas the validation loss drops early, within about 50 epochs for the box loss and 10 epochs for the segmentation loss, and then stays roughly flat with large epoch-to-epoch fluctuations (around 1.0 for the box loss and 1.6--2.0 for the segmentation loss), with the segmentation validation loss drifting upward after roughly epoch 150; the widening gap between training and validation curves is the signature of overfitting on a small dataset. The mAP curves (Figures~\ref{fig:yolo_map50} and~\ref{fig:yolo_map5095}) tell the complementary story: validation mAP@50 exceeds 0.90 within the first 25 epochs for both boxes and masks and fluctuates between about 0.85 and 0.96 thereafter, while the stricter mAP@50--95 reaches about 0.70 by epoch 40, after which its peaks creep upward only slowly, to about 0.72 at the best epoch (143, dashed line).

The best epoch was selected by the Ultralytics package as the one with the highest validation mask mAP@50--95. This metric was chosen because it rewards segmentation quality, which directly affects the performance of the full pipeline. Overfitting set in quickly during training, most likely because of the small dataset, but mAP@50--95 continued to improve at a slower rate; early stopping therefore allowed the point at which mAP stopped improving to be selected without proceeding too far into overfitting.

\subsubsection{Test Results}
\yolo{} performed comparably on the 187-image test set and on the validation set, with test mAP values slightly above the validation curves in Figure~\ref{fig:yolo_training}. Table~\ref{tab:yolo_metrics} lists the detection and segmentation metrics of the best fold. Box and mask results track each other closely: mAP@50 is 0.9776 for boxes and 0.9710 for masks, indicating that nearly every tumor is found and localized at a coarse level, while the lower mAP@50--95 values (0.7636 and 0.7359) show that precise delineation of the tumor boundary at strict IoU thresholds remains the harder task. Precision (0.9735 for boxes and 0.9788 for masks) and recall (0.9618 and 0.9671) are both high and closely balanced, so \yolo{} produces few spurious detections and misses few tumors---a desirable property for the first stage of a chained pipeline, in which a missed tumor cannot be recovered downstream.

\begin{figure*}[t]
  \centering
  \begin{subfigure}[b]{0.25\textwidth}
    \centering
    \includegraphics[width=\linewidth]{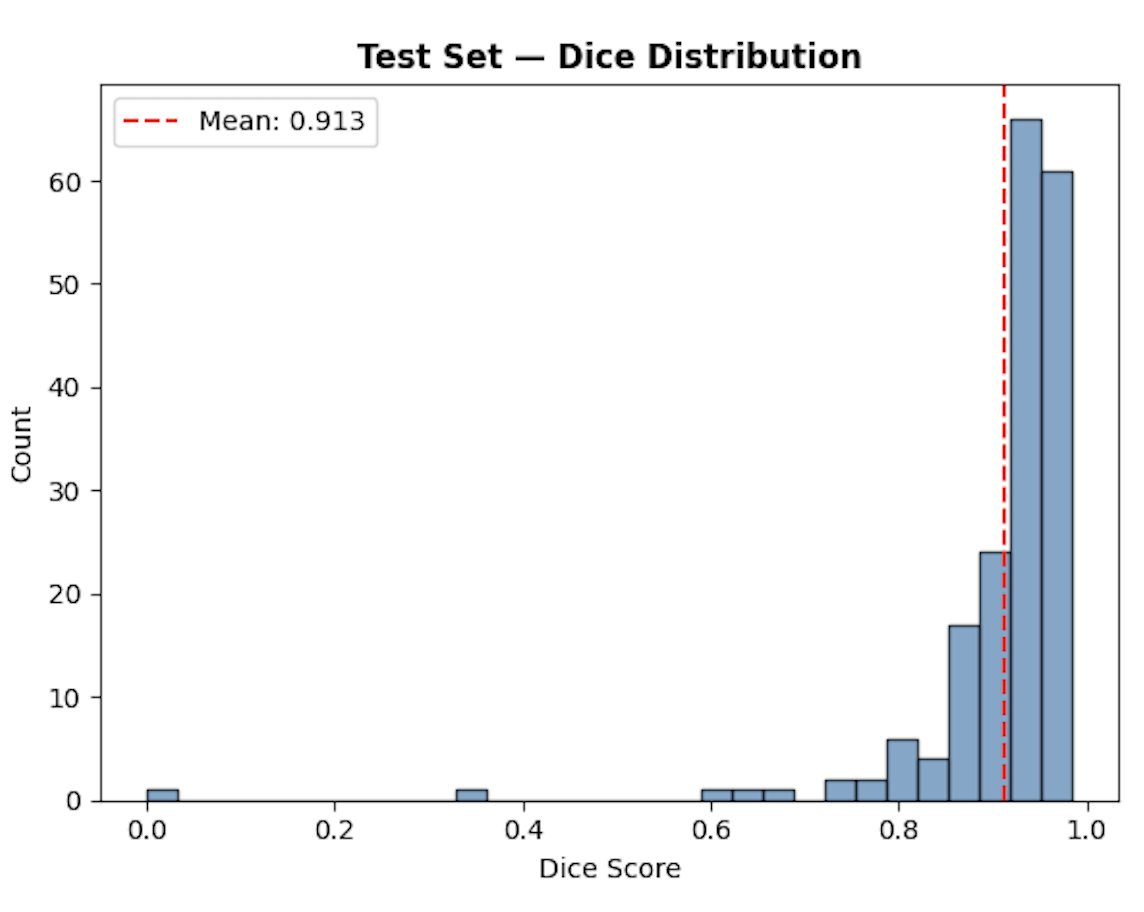}
    \caption{Distribution of Dice scores}
    \label{fig:yolo_dice_dist}
  \end{subfigure}\hfill
  \begin{subfigure}[b]{0.25\textwidth}
    \centering
    \includegraphics[width=\linewidth]{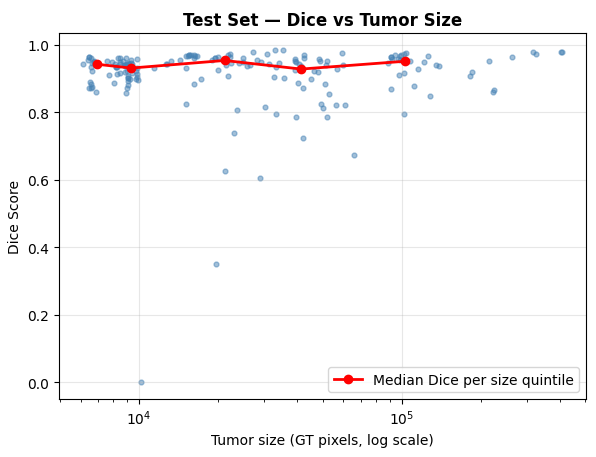}
    \caption{Dice score vs.\ ground-truth tumor size}
    \label{fig:yolo_dice_size}
  \end{subfigure}\hfill
  \begin{subfigure}[b]{0.25\textwidth}
    \centering
    \includegraphics[width=\linewidth]{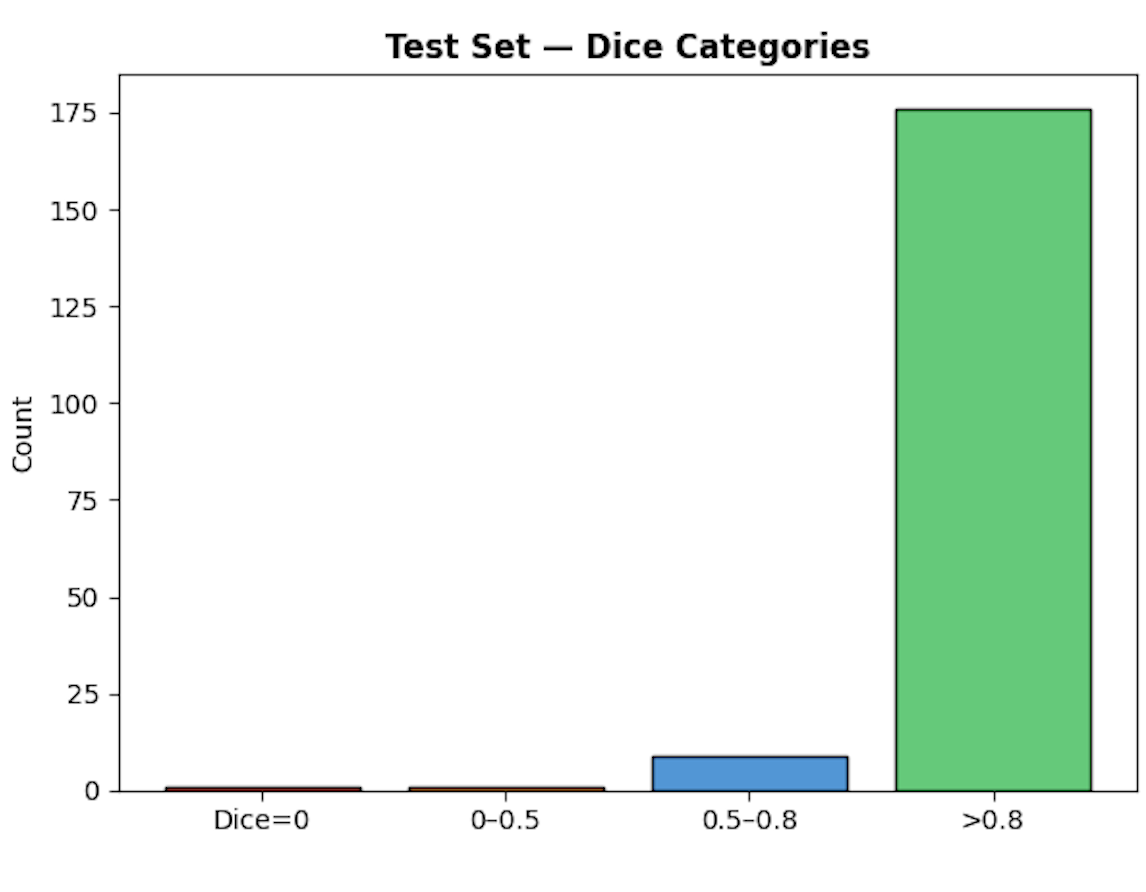}
    \caption{Dice score categories}
    \label{fig:yolo_dice_cat}
  \end{subfigure}
  \caption{\yolo{} segmentation Dice scores (best fold) on the 187-image test set: one image scored 0, one scored between 0 and 0.5, nine scored between 0.5 and 0.8, and 176 scored above 0.8.}
  \label{fig:yolo_dice}
\end{figure*}

Dice scores were also computed from the \yolo{} segmentation masks. Table~\ref{tab:yolo_dice} gives the summary statistics: the mean \dice{} is 0.9133 and the median 0.9414, with a standard deviation of 0.0988 that reflects a small number of severe failures rather than broad variability. Figure~\ref{fig:yolo_dice} shows the underlying distribution. The histogram in Figure~\ref{fig:yolo_dice_dist} is strongly left-skewed, with the bulk of images clustered between 0.85 and 1.00 and a long, thin tail extending to a single failure at 0; this skew explains why the median exceeds the mean. Figure~\ref{fig:yolo_dice_size} plots the \dice{} against ground-truth tumor size and shows no systematic dependence: the median \dice{} per size quintile stays between roughly 0.93 and 0.95, and the few low scores are spread over small and medium tumors alike. Figure~\ref{fig:yolo_dice_cat} bins the same scores into categories: one image scored 0, one scored between 0 and 0.5, nine scored between 0.5 and 0.8, and 176 of the 187 test images (94.1\%) achieved a \dice{} above 0.80.

\begin{table}[htbp]
  \centering
  \begin{minipage}[t]{0.47\linewidth}
    \centering
    \caption{\yolo{} detection and segmentation metrics on the test set (best fold).}
    \label{tab:yolo_metrics}
    \begin{tabular}{lc}
      \toprule
      \textbf{Metric} & \textbf{Value} \\
      \midrule
      Box mAP@50      & 0.9776 \\
      Box mAP@50--95  & 0.7636 \\
      \midrule
      Seg mAP@50      & 0.9710 \\
      Seg mAP@50--95  & 0.7359 \\
      \midrule
      Box precision   & 0.9735 \\
      Box recall      & 0.9618 \\
      \midrule
      Seg precision   & 0.9788 \\
      Seg recall      & 0.9671 \\
      \bottomrule
    \end{tabular}
  \end{minipage}\hfill
  \begin{minipage}[t]{0.47\linewidth}
    \centering
    \caption{\yolo{} segmentation \dice{} statistics on the test set (best fold).}
    \label{tab:yolo_dice}
    \begin{tabular}{lc}
      \toprule
      \textbf{Statistic} & \textbf{Value} \\
      \midrule
      Mean   & 0.9133 \\
      Median & 0.9414 \\
      Min    & 0.0000 \\
      Max    & 0.9846 \\
      Stdev  & 0.0988 \\
      \bottomrule
    \end{tabular}
  \end{minipage}
\end{table}

\subsubsection{Bounding Box Generation}
\label{sec:yolo_bbox}
\yolo{} produced a bounding-box prediction for every tumor it identified in the \bratious{} test set. The model was run at a confidence threshold of 0.25, yielding one bounding box per detected tumor region, and a padding of 20 pixels was applied uniformly to all boxes. At this threshold only one test image had no detection; it was not assigned a bounding box and received a \dice{} of 0 (Figure~\ref{fig:yolo_dice_cat}).

For \medsam{}, which takes the bounding-box coordinates together with the image, the padded boxes were exported to a JSON file in \texttt{xyxy} format alongside their confidence scores. Additional confidence thresholds could be applied at this stage and evaluated in future work. For \nnunet{}, which ingests whole images rather than box parameters, cropped NIfTI images were generated from the padded bounding-box coordinates; each NIfTI file stores the grayscale pixel data as a 3D array of shape (height, width, 1).

\subsection{nnU-Net}
\label{sec:nnunet_results}

\subsubsection{Uncropped Training and Baseline Results}
The first \nnunet{} model was trained on the original, uncropped \bratious{} images to establish a segmentation baseline. Training ran for 1,000 epochs and required 19.23 hours on an Intel Core i9-14900HX CPU with an NVIDIA RTX 3500 Ada Generation GPU. Following the \nnunet{} defaults~\cite{nnUNet}, the loss was a combination of cross-entropy and Dice loss, and the learning rate decayed per epoch from 0.010 to 0.000. The model reached its best performance at epoch 930 with a pseudo-Dice of 91.17\%; at that epoch the training loss was $-0.9735$ and the validation loss was $-0.8232$. Figure~\ref{fig:nnunet_uncropped_loss} shows the training curves: the training loss keeps decreasing across all 1,000 epochs, while the validation loss levels off within the first 100 epochs and the moving-average validation pseudo-Dice rises steadily to its plateau around 0.90, which is why the best checkpoint was reached only late in training. For the final evaluation, the five independently trained folds were ensembled by averaging their predicted probabilities. On the 187 held-out uncropped test images, the ensemble achieved a mean \dice{} of 0.927 and a median of 0.959. All \nnunet{} ensemble results are summarized in Table~\ref{tab:nnunet_dice}.

\subsubsection{Cropped Training and Cropped Results}
A second \nnunet{} model was trained on the cropped \bratious{} data, i.e., small windows around each tumor derived from the ground-truth labels. This model reached its best epoch far sooner, at epoch 77, with a pseudo-Dice of 94.67\%, and completed 1,000 epochs in 15.92 hours. At epoch 77 the training loss was $-0.907$ and the validation loss was $-0.7513$. Figure~\ref{fig:nnunet_cropped_loss} shows its training curves: in contrast to the uncropped model, the validation pseudo-Dice jumps to approximately 0.94 within the first 50 epochs and remains flat thereafter, while the validation loss reaches its minimum early and slowly worsens over the remaining epochs (from about $-0.73$ to $-0.62$), indicating that further training brought no benefit once the tumor-centered windows had been learned. After reconstruction into the original image coordinate system (Section~\ref{sec:reconstruction}), the cropped five-fold ensemble achieved a mean \dice{} of 0.923 and a median of 0.957 on 186 held-out images.

\subsubsection{Cross-Evaluation Results}
\label{sec:nnunet_cross}
To test generalization, each model was also used to segment the test set it was \emph{not} trained on. The uncropped baseline model produced a mean \dice{} of only 0.369 on the cropped test set, whereas the cropped model applied to the original, uncropped test set achieved a mean \dice{} of 0.845 and a median of 0.899. This evaluation predates the five-fold ensembles, so its scores are not directly comparable with Table~\ref{tab:nnunet_dice}.

\subsubsection{Evaluation on YOLO26 Outputs}
Finally, the \yolo{}--\nnunet{} model-chaining pipeline was evaluated by passing the \yolo{}-generated bounding-box crops, or the full frame when no box was accepted, into the segmentation ensembles (Table~\ref{tab:nnunet_dice}). Two patterns stand out across the four evaluations. First, on inputs that match their training data the two ensembles are almost indistinguishable (mean \dice{} 0.927 versus 0.923), so cropping the training data did not cost accuracy. Second, the two ensembles react very differently to \yolo{} inputs. The uncropped ensemble loses 0.042 in mean \dice{} (0.927 to 0.885) and keeps a median of 0.933, the highest of the chained \nnunet{} configurations. The cropped ensemble falls to a mean of 0.707 with a standard deviation of 0.307, but its median of 0.907 shows that at least half of the images are still segmented well. The low mean is driven by a subset of failures (minimum 0.092): these statistics require at least 39 of the 187 images to score below 0.8.

\begin{table}[htbp]
  \centering
  \caption{Five-fold ensemble \nnunet{} \dice{} summary statistics across evaluation sets. $N$ is the number of test images; ``YOLO'' denotes the test set cropped with \yolo{}-predicted bounding boxes, with the full frame used as a fallback.}
  \label{tab:nnunet_dice}
  \small
  \setlength{\tabcolsep}{3pt}
  \begin{tabular}{llcccccc}
    \toprule
    \textbf{Test Set} & \textbf{Model} & $\boldsymbol{N}$ & \textbf{Mean} & \textbf{Median} & \textbf{Min} & \textbf{Max} & \textbf{Stdev} \\
    \midrule
    Uncropped                  & Uncropped & 187 & 0.927 & 0.959 & 0.370 & 0.992 & 0.092 \\
    Cropped                    & Cropped   & 186 & 0.923 & 0.957 & 0.000 & 0.989 & 0.114 \\
    \midrule
    \multirow{2}{*}{YOLO}      & Uncropped & 187 & \textbf{0.885} & \textbf{0.933} & 0.384 & 0.990 & 0.105 \\
                               & Cropped   & 187 & 0.707 & 0.907 & 0.092 & 0.989 & 0.307 \\
    \bottomrule
  \end{tabular}
\end{table}

\begin{figure*}[t]
  \centering
  \begin{subfigure}[b]{0.34\textwidth}
    \centering
    \includegraphics[width=\linewidth]{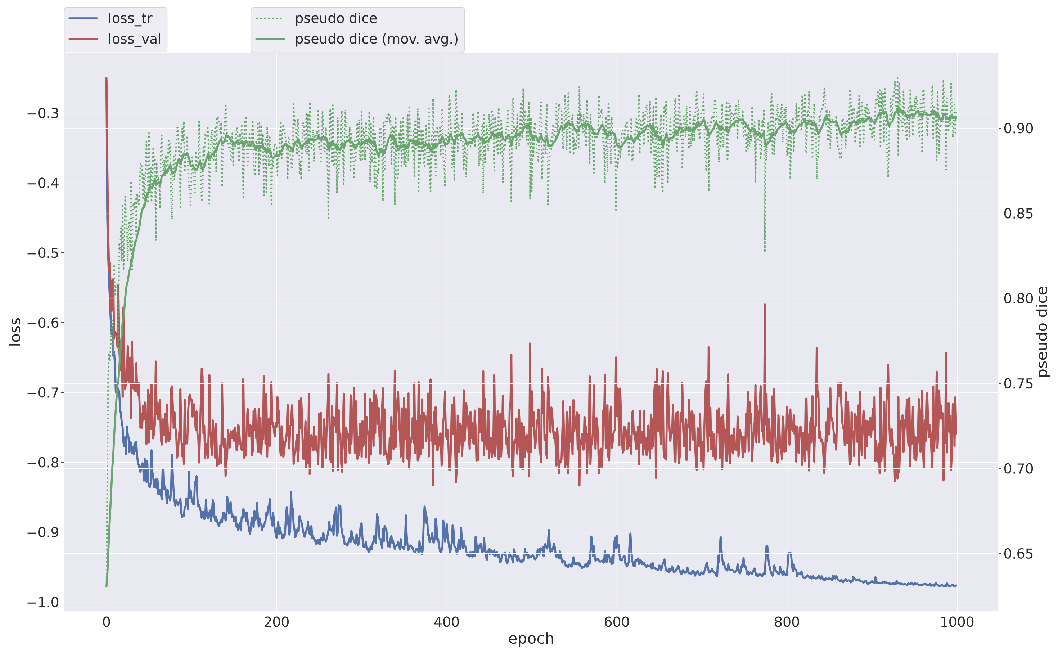}
    \caption{Uncropped model (best epoch 930)}
    \label{fig:nnunet_uncropped_loss}
  \end{subfigure}\hfill
  \begin{subfigure}[b]{0.34\textwidth}
    \centering
    \includegraphics[width=\linewidth]{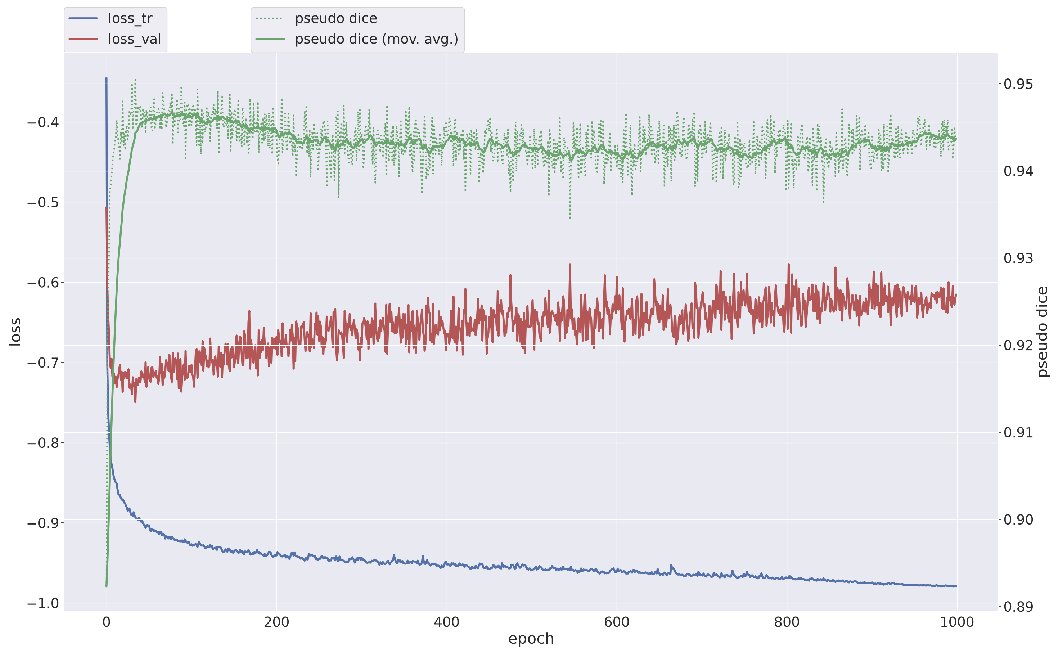}
    \caption{Cropped model (best epoch 77)}
    \label{fig:nnunet_cropped_loss}
  \end{subfigure}
  \caption{\nnunet{} training loss (blue), validation loss (red), and validation pseudo-Dice (green, right axis) over 1,000 epochs for the models trained on the original (uncropped) and the cropped \bratious{} data.}
  \label{fig:nnunet_loss}
\end{figure*}

\subsection{MedSAM2}
\label{sec:medsam_results}

For every \medsam{} training run, the loss was a combination of focal (mask) loss, Dice loss, IoU loss, and classification loss. Two learning rates were used, one for the image encoder ($1.00 \times 10^{-5}$) and another for the rest of the model ($5.00 \times 10^{-5}$), the same scheme used in the original \medsam{} paper to ``preserve learned features''~\cite{MedSAM2}.

\subsubsection{Training and Baseline Results}
\label{sec:medsam_baseline}
Five \medsam{} models, one per cross-validation fold, were first trained on the original \bratious{} images; we refer to these as the ``uncropped'' models. Training ran for 200 epochs, and each model's validation loss plateaued around epoch 50. Figure~\ref{fig:medsam_uncropped_loss} decomposes the loss of the best fold into its components: all four training curves keep decreasing over the 200 epochs, whereas the total, Dice, and IoU validation losses largely flatten after about epoch 50 (total of about 0.92) and the validation mask (focal) loss edges up only slightly, from about 0.022 to 0.023.

To establish a baseline, the uncropped models were evaluated on the test set with the input bounding box set to cover the whole region of interest (ROI) of each test image. The outputs of the five models were averaged, and the mean was thresholded at 0.5 to produce the final prediction. In this configuration the models achieved a mean \dice{} of 0.572 and a median of 0.509.

\subsubsection{Evaluation with YOLO26 Bounding Boxes}
Model chaining was implemented for \medsam{} by using the \yolo{} bounding-box output as the prompt for the \medsam{} models. \yolo{} predicted bounding boxes for the individual tumors in each test image, and the five models were run on each bounding box and their outputs again averaged. The models achieved a mean \dice{} of 0.908 and a median of 0.939 (Table~\ref{tab:medsam_dice}), demonstrating that prompting with tumor bounding boxes substantially improves the segmentation performance of \medsam{}.

\subsubsection{Training on Cropped Images and Evaluation with YOLO26}
\begin{figure*}[t]
  \centering
  \begin{subfigure}[b]{0.44\textwidth}
    \centering
    \includegraphics[width=\linewidth,trim=0 34 0 10,clip]{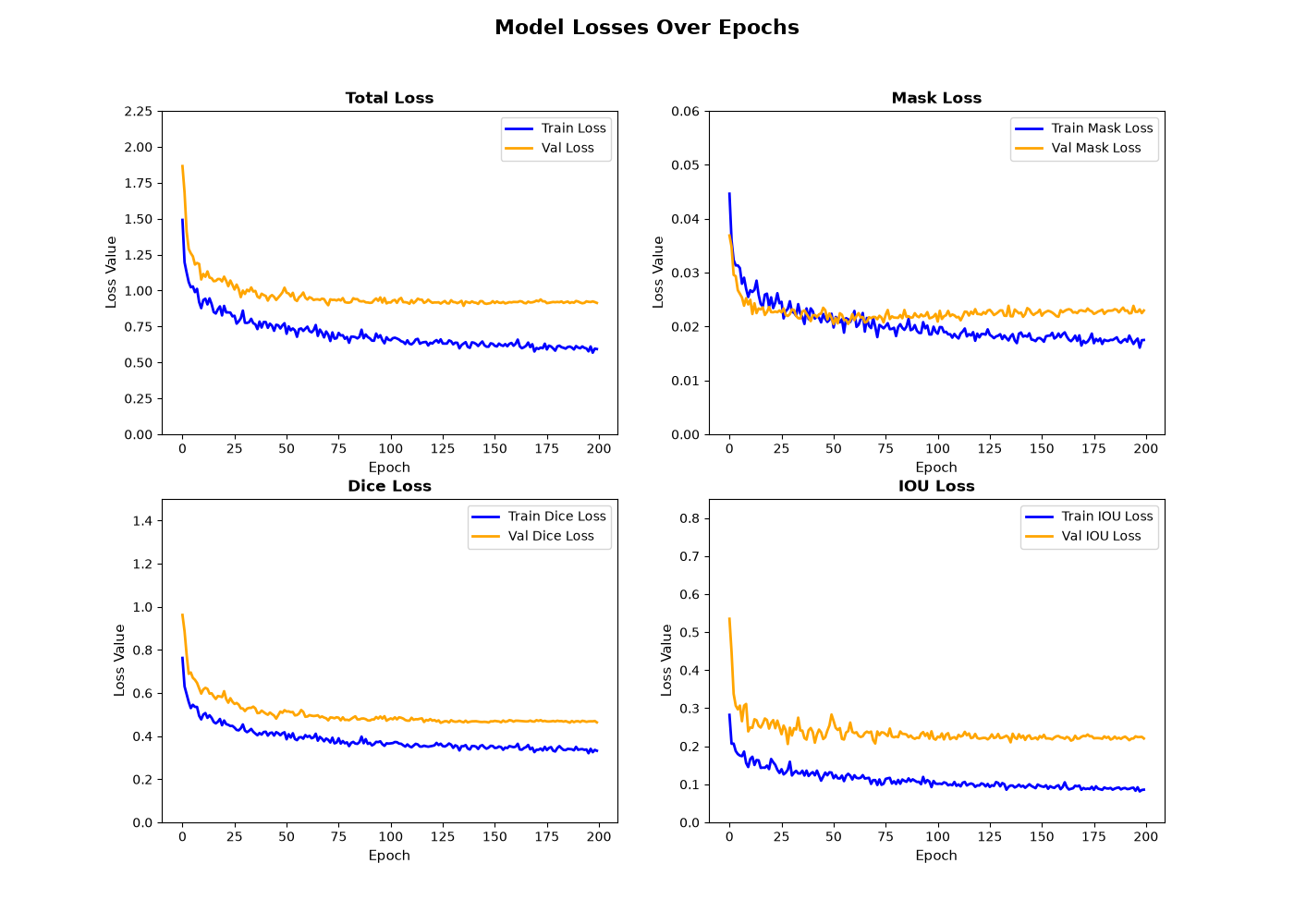}
    \caption{Uncropped model (best fold)}
    \label{fig:medsam_uncropped_loss}
  \end{subfigure}\hfill
  \begin{subfigure}[b]{0.44\textwidth}
    \centering
    \includegraphics[width=\linewidth,trim=0 34 0 10,clip]{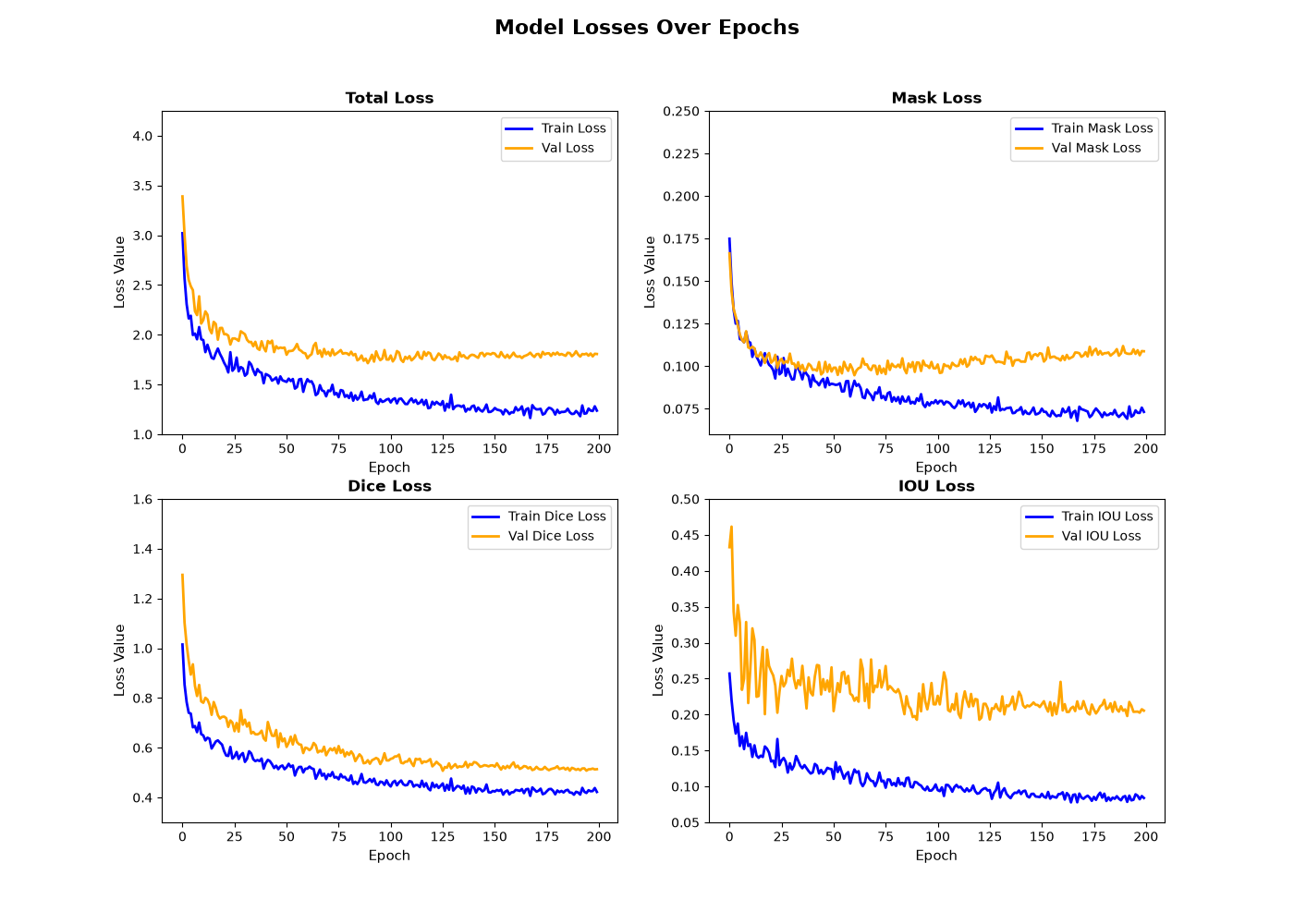}
    \caption{Cropped model (best fold)}
    \label{fig:medsam_cropped_loss}
  \end{subfigure}
  \caption{\medsam{} training (blue) and validation (orange) losses over 200 epochs for the best fold of the uncropped and cropped models, decomposed into total, mask (focal), Dice, and IoU loss.}
  \label{fig:medsam_loss}
\end{figure*}

A ``cropped'' \bratious{} dataset was created by using each scan's ground-truth segmentation to crop the scan down to the labeled region, and five further \medsam{} models, the ``cropped'' models, were trained on it, one per fold. Training ran for 200 epochs on four NVIDIA RTX A5000 GPUs, and each model's validation loss again plateaued around epoch 50.
As Figure~\ref{fig:medsam_cropped_loss} shows for the best fold, the cropped model follows the same pattern as the uncropped one, but its total, mask, and Dice losses are larger (final validation total of about 1.80 versus 0.92, mask of about 0.11 versus 0.023), while the IoU loss is similar; its validation mask loss also creeps upward after the plateau, from about 0.10 to 0.11, consistent with the tighter crops leaving less context for boundary prediction.

To evaluate the cropped models, the \yolo{} bounding boxes were used to crop the test images. These crops were passed to \medsam{} with the input bounding box set to cover the entire cropped image. The models achieved a mean \dice{} of 0.883 and a median of 0.916.

Table~\ref{tab:medsam_dice} summarizes the three \medsam{} evaluations. The effect of the prompt is striking: replacing the whole-ROI prompt with \yolo{} boxes raises the mean \dice{} of the same uncropped models from 0.572 to 0.908 and the median from 0.509 to 0.939, while cutting the standard deviation by more than half (0.242 to 0.095) and raising the worst case from 0.123 to 0.368. The cropped models evaluated on \yolo{} crops are slightly behind (0.883 mean, 0.916 median) but still far above the whole-ROI baseline.

\begin{table}[htbp]
  \centering
  \caption{Five-fold \medsam{} \dice{} summary statistics across evaluation sets. ``YOLO'' denotes prompting (uncropped models) or cropping (cropped models) with \yolo{}-predicted bounding boxes.}
  \label{tab:medsam_dice}
  \small
  \setlength{\tabcolsep}{3.5pt}
  \begin{tabular}{llccccc}
    \toprule
    \textbf{Test Set} & \textbf{Model} & \textbf{Mean} & \textbf{Median} & \textbf{Min} & \textbf{Max} & \textbf{Stdev} \\
    \midrule
    Uncropped                  & Uncropped & 0.572 & 0.509 & 0.123 & 0.986 & 0.242 \\
    \midrule
    \multirow{2}{*}{YOLO}      & Uncropped & \textbf{0.908} & \textbf{0.939} & 0.368 & 0.985 & 0.095 \\
                               & Cropped   & 0.883 & 0.916 & 0.316 & 0.988 & 0.103 \\
    \bottomrule
  \end{tabular}
\end{table}

\subsection{Combined Pipeline}
\label{sec:combined_pipeline}

To identify potential performance bottlenecks in a real-world setting, the full \yolo{}--\nnunet{} pipeline was assembled and timed. Images were processed one at a time to emulate a surgical video feed. Over all test-set images, the average total time to segment a full image was 1.054 seconds. Table~\ref{tab:timing} breaks this down by stage. The bottleneck is the preprocessing stage, which averages 0.893 seconds---about 85\% of the total---and is the slowest stage at every quantile except the minimum. By contrast, \yolo{} bounding-box generation averaged 0.051 seconds and \nnunet{} segmentation 0.067 seconds per image, with file saving and moving between stages adding only 0.029 and 0.014 seconds. For both models the median (0.027\,s and 0.024\,s) is far below the mean, and the maxima (2.198\,s and 1.452\,s) are more than an order of magnitude above the 75th percentile (0.030\,s and 0.053\,s), so the means are inflated by a few isolated outliers rather than by typical behavior; in the typical case the two inference stages together take about 50\,ms. The model-chaining approach therefore maintains low-latency inference, making it viable for real-time intraoperative segmentation and visualization. To address the preprocessing delay, future pipeline designs may explore optimizations such as parallel processing, GPU multithreading, or alternative preprocessing libraries.

\begin{table}[htbp]
  \centering
  \caption{Per-image processing time (seconds) for each stage of the \yolo{}--\nnunet{} pipeline on the test set. ``Save'' and ``Move'' are the file-handling steps between stages.}
  \label{tab:timing}
  \setlength{\tabcolsep}{4pt}
  \begin{tabular}{lccccc}
    \toprule
    \textbf{Statistic} & \textbf{Preprocess} & \textbf{YOLO26} & \textbf{Save} & \textbf{nnU-Net} & \textbf{Move} \\
    \midrule
    Mean   & 0.893 & 0.051 & 0.029 & 0.067 & 0.014 \\
    Median & 0.928 & 0.027 & 0.025 & 0.024 & 0.012 \\
    Min    & 0.013 & 0.023 & 0.000 & 0.006 & 0.006 \\
    25\%   & 0.808 & 0.025 & 0.020 & 0.006 & 0.011 \\
    75\%   & 1.038 & 0.030 & 0.034 & 0.053 & 0.016 \\
    Max    & 2.257 & 2.198 & 0.074 & 1.452 & 0.033 \\
    Stdev  & 0.433 & 0.223 & 0.011 & 0.193 & 0.004 \\
    \bottomrule
  \end{tabular}
\end{table}

\section{Discussion}
\label{sec:discussion}

\subsection{YOLO26}
\label{sec:yolo_discussion}

\yolo{} performed strongly after transfer learning on \bratious{}, indicating that it may be viable in medical settings. Similar studies have established a Dice score of 0.8 to 0.85 as the threshold for clinical viability~\cite{esteban2026}, and with \yolo{} segmentation alone 94.1\% of the test images exceeded the lower end of that range, a \dice{} of 0.8 (Figure~\ref{fig:yolo_dice_cat}).

\yolo{} nevertheless produced some outliers with low Dice scores: two images fell below a \dice{} of 0.5, one of which was the single image in which no tumor was detected at all, giving a \dice{} of 0. There was no meaningful correlation between tumor size and the ability of \yolo{} to segment the tumor accurately (Figure~\ref{fig:yolo_dice_size}), which suggests that these failures stem from image-specific factors such as low contrast or artifacts~\cite{Cepeda} rather than from a systematic weakness on small or large tumors.

When the full pipeline is assembled around \yolo{}'s bounding boxes, the penalty incurred by an inaccurate \yolo{} prediction must be considered. If a predicted box is smaller than the ground truth or crops part of it out, that context is lost entirely for any cropped image delivered to \nnunet{} or \medsam{}. Padding mitigates this loss, and a more systematic study of padding sizes would be a meaningful continuation of this work. A more aggressive confidence threshold for \yolo{}'s bounding boxes is another possible refinement: a threshold of 0.90, for instance, would leave approximately 70 test images uncropped---still a minority of the set---while more cautiously ensuring that ground-truth tissue is not discarded. Jointly tuning the confidence threshold and padding would help optimize the full pipeline.

\subsection{nnU-Net}
\label{sec:nnunet_discussion}

The \nnunet{} results reveal several insights. Training on the cropped \bratious{} data derived from the ground-truth labels led to substantially faster convergence: by removing the background ultrasound, the cropped model reached its optimum at epoch 77 compared with epoch 930 for the uncropped baseline (Figure~\ref{fig:nnunet_loss}), so its best checkpoint was available more than ten hours sooner, although both runs completed the full 1,000 epochs. This speed-up came at no real cost in accuracy: on their matching test sets the uncropped ensemble achieved a mean \dice{} of 0.927 on 187 images and the cropped ensemble 0.923 on 186 images, and on the 186 test images shared by both the uncropped model was only slightly better (0.929 versus 0.923). However, the cross-evaluation (Section~\ref{sec:nnunet_cross}) showed that neither model generalized well outside the data distribution it was trained on. The uncropped model degraded sharply on cropped images (mean \dice{} 0.369), which suggests that a model trained on full images loses the context it relies on when forced to predict on a small window around the tumor. Conversely, without the tight window constraint, the cropped model struggled on the full ultrasound view (mean \dice{} 0.845).

Using the \yolo{}-generated inputs instead of the matched test sets lowered the performance of both ensembles. For the uncropped ensemble the drop was modest: the mean \dice{} decreased from 0.927 to 0.885 and the median from 0.959 to 0.933. Some loss is expected in a two-stage pipeline, since the detector's predicted boxes may introduce misalignments, over-estimations, or under-estimations of the tumor extent. For the cropped ensemble the drop was much larger, from 0.923 to 0.707 in mean and from 0.957 to 0.907 in median. This reduction was largely associated with full-frame fallback images, which lack the tumor-centered windows the model was trained on. The one image without a detection at the 0.25 threshold cannot explain it; Table~\ref{tab:nnunet_dice} is consistent with $\sim$70 such images, as expected at a threshold of 0.90 (Section~\ref{sec:yolo_discussion}). Chaining nevertheless kept the median \dice{} above the 0.90 benchmark~\cite{baseline} for both ensembles, and the uncropped ensemble remained strong in the mean as well, which supports model chaining for real-time clinical use provided that the segmentation model receives the kind of input it was trained on.

\subsection{MedSAM2}
\label{sec:medsam_discussion}

During training, \medsam{} exhibited a typical learning trajectory: training and validation losses decreased over the initial epochs, after which the validation loss plateaued at around epoch 50 while the validation focal (mask) loss began to drift upward, mainly for the cropped model (Figure~\ref{fig:medsam_loss}). This increase in focal loss suggests that this model was becoming worse at predicting the precise edges and boundaries of the segmentation.

\begin{figure}[h!]
  \centering
  \includegraphics[width=0.8\linewidth]{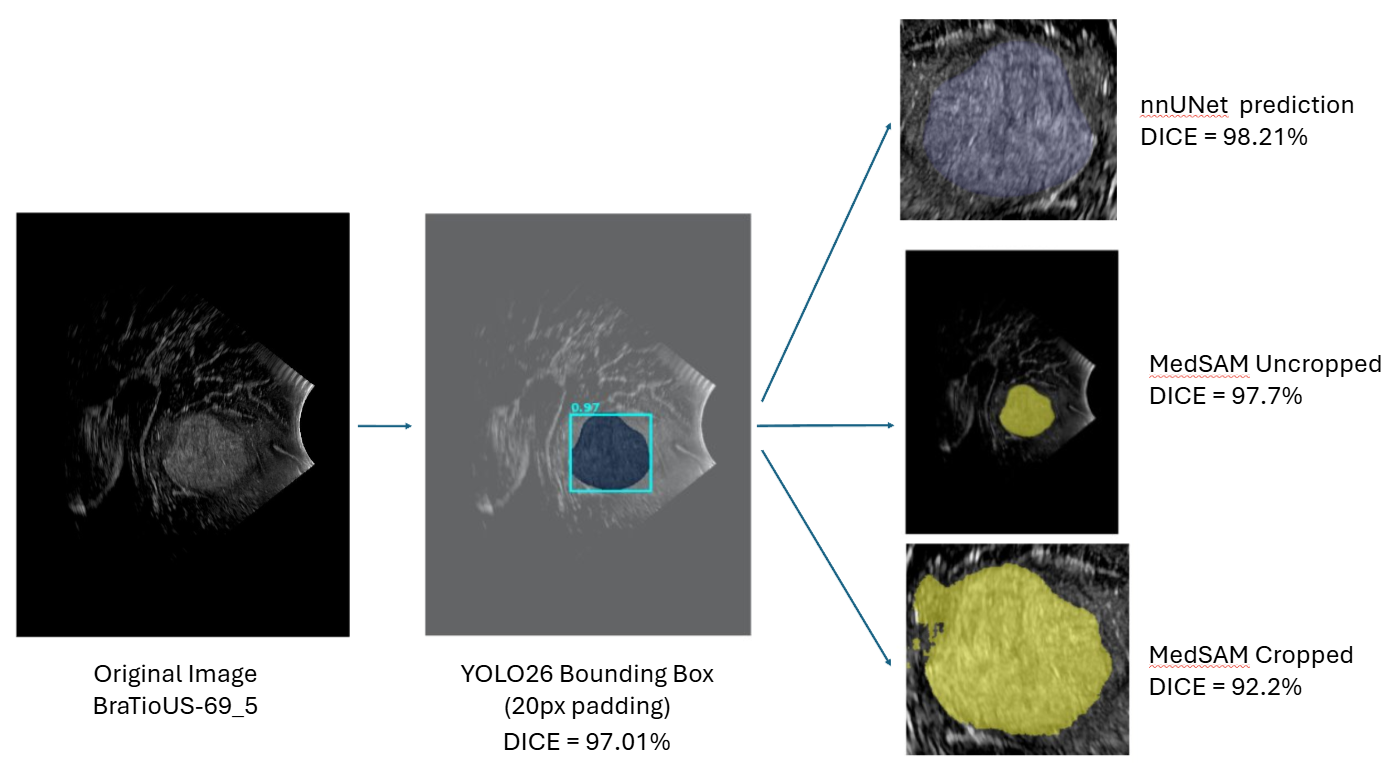}
  \caption{Pipeline outputs on test image \bratious{} 69, slice 5: the padded \yolo{} box (Dice 97.01\%) is segmented by \nnunet{} (98.21\%), the uncropped \medsam{} model (97.7\%), and the cropped \medsam{} model (92.2\%).}
  \label{fig:pipeline_example}
\end{figure}

When the uncropped \medsam{} models were evaluated with whole-ROI prompts to obtain the baseline in Section~\ref{sec:medsam_baseline}, they frequently produced false positives, classifying large portions of the ROI as tumor; in the worst cases they segmented almost the entire scan as tumor. This behavior is consistent with the prompt-driven design of the Segment Anything family, which segments whatever object the prompt encloses~\cite{kirillov2023sam}: a box covering the whole ROI gives the model no indication of where the tumor lies. Using \yolo{}'s bounding boxes to localize the tumors significantly improved \medsam{}'s performance (Table~\ref{tab:medsam_dice}), yielding higher Dice scores and more accurate segmentations. Prompting the uncropped models with \yolo{} boxes (mean \dice{} 0.908) proved more beneficial than training and evaluating on cropped images (mean \dice{} 0.883).

Figure~\ref{fig:pipeline_example} illustrates the outputs of each pipeline stage on a single test image (\bratious{} case 69, slice 5). \yolo{} detects the tumor with a confidence of 0.97 and places a padded bounding box around it (Dice 97.01\% for its own mask). \nnunet{} (Dice 98.21\%) and the uncropped \medsam{} model prompted with the \yolo{} box (Dice 97.7\%) both segment the tumor almost perfectly, whereas the mask of the cropped \medsam{} model (Dice 92.2\%) extends to the edge of the crop and includes small spurious fragments, consistent with the lower mean score of the cropped models in Table~\ref{tab:medsam_dice}.

\subsection{Future Work}
\label{sec:future_work}

The accelerated convergence observed for both segmentation models when bounding boxes or cropped images are supplied prior to segmentation merits further exploration, both as a means of accelerating hyperparameter tuning and of reducing training time. The initial improvement in accuracy obtained by chaining a detector with a segmentation model can also be applied to other types of medical imaging research. Finally, as discussed in Sections~\ref{sec:yolo_discussion} and~\ref{sec:combined_pipeline}, tuning the detector's confidence threshold and padding and optimizing the preprocessing stage are the most direct paths to improving the accuracy and latency of the full pipeline.

\section{Conclusion}
\label{sec:conclusion}

This study addressed the need for a real-time, automated glioma segmentation model for intraoperative ultrasound (ioUS) images. The results show that \nnunet{} outperformed \yolo{} alone (mean DSC 0.927 for the uncropped ensemble versus 0.9133 for the \yolo{} masks), while the chained \yolo{}--\medsam{} pipeline performed on par with \yolo{} alone (mean 0.908 and median 0.939 versus 0.9133 and 0.9414).
For \medsam{}, incorporating the \yolo{} bounding box was highly beneficial, raising the median DSC from 0.509 to 0.939 (mean 0.572 to 0.908), and shows that an automatically generated bounding box can replace manual prompting. At the same time, \medsam{} was only feasible within the full pipeline when given \yolo{}'s boxes, which indicates a strong reliance on point or bounding-box input and suggests that a two-model system can boost the performance of models that require such prompts.

In contrast, \nnunet{} proved feasible both as a standalone model and as part of the \yolo{}--\nnunet{} pipeline. The uncropped five-fold ensemble achieved the highest overall \nnunet{} mean DSC of 0.927 and median DSC of 0.959 on original ultrasound images, and it retained a median DSC of 0.933 on \yolo{}-generated inputs; both exceed the benchmark median DSC of 0.90 reported by Cepeda et al.~\cite{baseline}. The ground-truth-cropped ensemble achieved a comparable mean DSC of 0.923 but dropped to 0.707 on the evaluated \yolo{}-generated inputs. This reduction was largely associated with full-frame fallback images, emphasizing the importance of input consistency in chained segmentation pipelines; adaptive routing between full-frame and crop-trained models warrants further investigation. Notably, the cropped \nnunet{} model achieved its best results at epoch 77, compared with the 1,000-epoch runs of the benchmark paper, a trade-off that may well be reasonable for the end user.

Lastly, the full pipeline demonstration showed strong promise for real-time surgical application, with inference times averaging just 0.051 seconds for \yolo{} and 0.067 seconds for \nnunet{}. Although future optimizations must address the current 0.893-second preprocessing bottleneck, the core inference pipeline is highly efficient. Overall, model chaining provides an effective way to segment gliomas from 2D ioUS data alone and offers neurosurgeons a useful tool for maximizing glioma resection.

\bibliographystyle{ACM-Reference-Format}
\bibliography{references}

\end{document}